\documentclass[wcp]{jmlr}

\usepackage{longtable}

\usepackage{booktabs}

\usepackage{lineno}
\usepackage{wrapfig}

\makeatletter
\let\Ginclude@graphics\@org@Ginclude@graphics 
\makeatother

\jmlrvolume{353,}
\jmlryear{2026}
\jmlrworkshop{ACML 2026}

\title[CASCADE: Detection and Refinement of Noisy KGs with LLMs]{CASCADE: Calibration-Aligned, Structure-Aware, Self-Consistent Refinement of Noisy Knowledge Graphs}

 \author{\Name{Haji Gul} \Email{23h1710@ubd.edu.bn}\\
  \Name{Piotr Koniusz} \Email{piotr.koniusz@unsw.edu.au}\\
   \addr School of Digital Science, Universiti Brunei Darussalam, Brunei Darussalam\\
\addr University of New South Wales, Sydney, Australia; CSIRO Data61}

\editors{Andy Song, Bo Han and Sarah Erfani}

\begin{document}

\makeatletter
\let \@jmlrpages \@empty
\renewcommand*{\@titlefoot}{\scriptsize\copyright\space\@jmlryear
  \space\@jmlr@authors.\hfill Accepted by ACML 2026.}
\makeatother

\maketitle

\begin{abstract}
Knowledge graphs (KGs) encode facts as (head, relation, tail) triples, but automatically constructed or continuously updated KGs are inevitably contaminated by erroneous triples that degrade downstream tasks such as Knowledge Graph Completion (KGC). Recent work shows that Large Language Models (LLMs) can detect and refine such noise, yet existing approaches rely on a single greedy LLM judgment, accept the model's yes/no answer at face value, and refine erroneous triples using semantic similarity alone. These approaches leave various problems unaddressed: the brittleness of single-sample reasoning, the absence of any reliable uncertainty estimate, and the neglect of graph structure during both detection and refinement. This study proposes CASCADE (\textbf{C}alibration-Aligned, Structure-\textbf{A}ware, \textbf{S}elf-\textbf{C}onsistent \textbf{A}daptive \textbf{D}etection and r\textbf{E}finement), a neuro-symbolic framework that (1)~aggregates $K$ stochastic self-consistency reasoning chains into a soft vote whose disagreement entropy provides a low-cost uncertainty signal; (2)~fuses the LLM vote, GNN-style structural plausibility score and calibrates the result to minimise Expected Calibration Error (ECE), since textual and relational evidence are complementary and LLM confidences are poorly calibrated; (3)~routes triples through an adaptive abstention gate that defers low-confidence decisions to review rather than forcing a confident mistake; and (4)~refines flagged triples with a joint objective combining semantic similarity, structural plausibility, and LLM agreement, committing a correction only when it clears an acceptance threshold, so that a low-quality guess is dropped rather than injected as a new error. On the WN18RR and FB15k-237 benchmarks under $10\%$, $20\%$, and $30\%$ injected noise, CASCADE improves noise-detection F1 over the strongest prior LLM-based detector (LLM\_sim) by up to $2.7$ points, type-consistent hard negatives (CoDEx-S). It reduces ECE by $70\%$, lifts refinement accuracy by $4$ to $6$ points, and yields the best downstream KGC performance among all noise-handling baselines, most notably under high-noise conditions, where reliable uncertainty estimates matter most.
\end{abstract}


\section{Introduction}
\label{sec:intro}
Knowledge Graphs (KGs) represent interconnected facts in a structured form and underpin applications from question answering and recommendation to retrieval-augmented generation. A KG is a set of triples $\langle h, r, t\rangle$, where $h$ and $t$ are entities and $r$ is their relation. Because large KGs are built automatically from heterogeneous text or curated incrementally, they inevitably contain noise: erroneous or misaligned triples ranging from factual errors to low-quality extraction artefacts \citep{hong2021rule}. Such noise is widespread; automatically constructed KGs such as NELL are estimated to contain roughly $25\%$ erroneous triples \citep{zhang2022caged}, and it propagates downstream: KGC, which predicts missing links, implicitly assumes a clean KG and degrades sharply as noise grows \citep{xie2018}. The cost extends beyond link prediction: one erroneous triple can surface as a confidently wrong answer, propagate through multi-hop reasoning, or corrupt an LLM's context, failures harder to detect than a drop in an offline KGC metric. Reliable, uncertainty-aware cleaning therefore matters for every system built on the graph.

Existing detectors range from embedding- and rule-based methods to LLMs, which encode broad factual knowledge and judge triple coherence semantically. The state-of-the-art LLM cleaner, LLM\_sim \citep{na2025}, prompts an LLM for a yes/no judgement on each triple given a retrieved similar triple as context, and refines flagged triples by semantic similarity. Despite strong results, it and other LLM-based cleaners rest on three assumptions at odds with research on trustworthy LLMs.
\textit{(1) Single-pass reasoning.} One greedy judgement is made per triple, whereas self-consistency over $K$ sampled reasoning chains both stabilises the decision and turns inter-chain disagreement into a free uncertainty estimate \citep{wang2023sc}; prior cleaners discard this signal.
\textit{(2) Unaligned confidence.} The binary answer is taken at face value, so a confidently wrong triple is indistinguishable from a correct one; deployment demands calibrated probabilities, where $0.8$ means an $80\%$ chance of noise \citep{guo2017calibration}.
\textit{(3) Structure-blind decisions.} Detection and refinement use textual similarity alone, ignoring the relational structure that neuro-symbolic and GNN methods exploit \citep{schlichtkrull2018rgcn, vashishth2020compgcn}.

To fill these gaps this paper introduces CASCADE, which keeps the strengths of LLM\_sim (contextual prompting, candidate generation, similarity-based selection) while replacing its single-pass, unaligned, structure-blind core. The main contributions are as follows.

\begin{itemize}
\item This study formalises limitations of single-pass LLM KG cleaning, namely single-sample reasoning, unaligned confidence, and structure-blindness, and proposes \textit{CASCADE}, a calibration-aligned, structure-aware, self-consistent framework, to address each. 
\item A fusion-then-calibration detection head is proposed to produce reliable uncertainty estimates. Fusing textual and structural evidence before post-hoc calibration cuts ECE by roughly $70\%$ over the strongest LLM baseline, making the abstention mechanism trustworthy and yielding a tunable coverage-risk trade-off.
\item A joint refinement objective combines semantic similarity, structural plausibility, and LLM agreement with a confidence-gated commit/drop decision. 
\item On WN18RR and FB15k-237 under $10/20/30\%$ noise, CASCADE improves detection F1, refinement accuracy, calibration (ECE), and downstream KGC over all baselines, with the largest gains in high-noise regimes. 
\end{itemize}

\section{Related Work}
\label{sec:related}
\textit{Embedding-based detection:} KGE models such as TransE \citep{bordes2013transe}, RotatE \citep{sun2019rotate}, DistMult \citep{yang2014distmult}, ComplEx \citep{trouillon2016complex}, and ExpressivE \citep{pavlovic2022expressive} score a triple by how well it satisfies a learned geometric relation (e.g.\ $h + r \approx t$) and flag low scorers as noise. Because they are trained on the contaminated graph itself, their scores degrade as noise grows \citep{xie2018}; in CASCADE's experiments, F1 falls by $24$ to $25$ points due to $10\%$ to $30\%$ noise.

\textit{Rule- and probability-based detection:} Rule-confidence methods \citep{hong2021rule} and probabilistic label-noise models \citep{garg2021noise, yi2019probabilistic} need no supervision but rely on fixed rules or distributional assumptions that grow stale on large, heterogeneous graphs. The contrastive detector CAGED \citep{zhang2022caged} scores triples against learned neighbourhoods and remains a strong non-LLM baseline.

\textit{PLM- and LLM-based cleaning:} PLMs such as GPT-2~XL judge a triple by the confidence of its verbalization, capturing surface semantics but missing implicit relations; LLMs add broad factual knowledge and act as soft knowledge bases \citep{petroni2019}. The closest prior work, LLM\_sim \citep{na2025}, retrieves a similar triple as context, prompts Llama-3 for a yes/no judgement, and refines flagged triples by selecting the most similar of five generated candidates, outperforming KGE, PLM, and rule-based baselines under high noise. CASCADE keeps this contextual-prompting and candidate-generation design but replaces its single-pass, uncalibrated, structure-blind core.

\textit{Self-consistency, calibration, and abstention:} Aggregating multiple sampled reasoning chains improves LLM reliability \citep{wang2023sc}; CASCADE additionally reads their disagreement as an uncertainty signal. Since LLM confidences align imperfectly with accuracy \citep{kadavath2022know}, post-hoc calibration by temperature scaling \citep{guo2017calibration} or isotonic regression \citep{zadrozny2002isotonic} corrects this, and selective prediction \citep{geifman2017selective} raises accuracy by abstaining on low-confidence inputs. Prior KG cleaners use none of these; CASCADE's fusion-then-calibration head and adaptive gate fill the gap.

\textit{Neuro-symbolic and GNN structure:} Relational GNNs such as R-GCN \citep{schlichtkrull2018rgcn} and CompGCN \citep{vashishth2020compgcn} exploit graph structure for relational tasks. CASCADE borrows this inductive bias in training-free form: a mean-aggregation message-passing scorer yields a structural plausibility signal that complements the LLM's textual judgement and is fused with its vote before calibration.

\section{Methodology}
\label{sec:method}
\begin{figure}[t]
\vspace{-0.5cm}
  \centering
   \includegraphics[width=\textwidth]{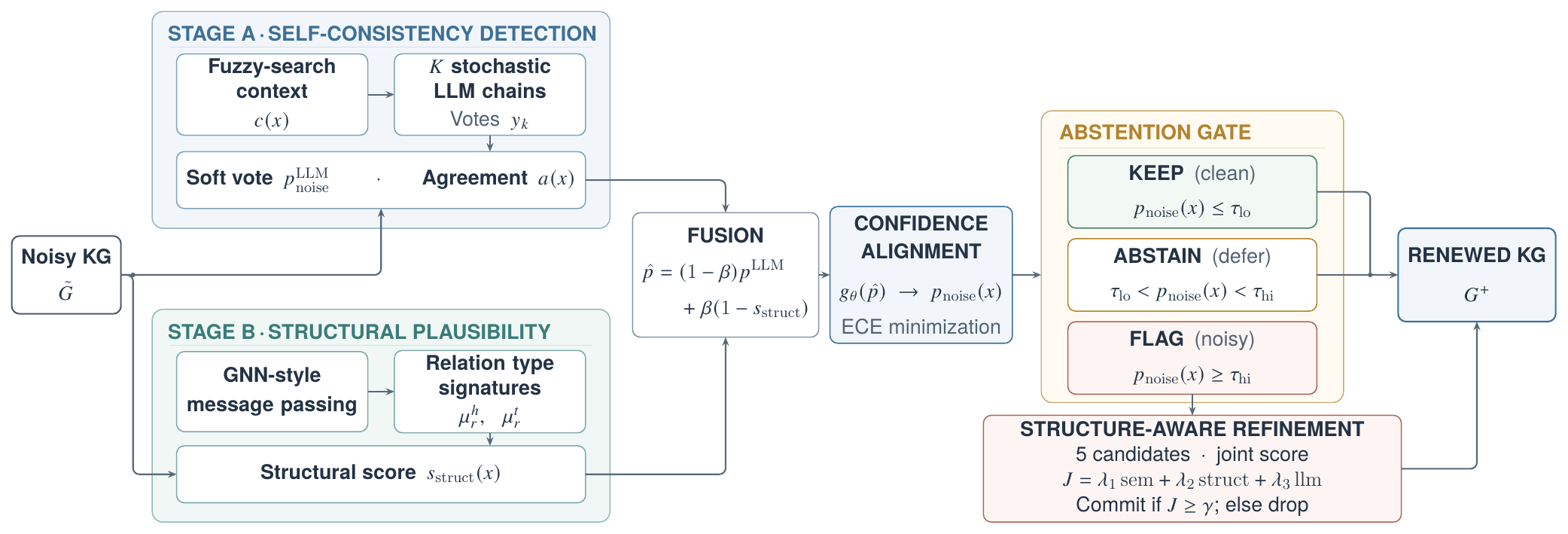}
    \caption{The CASCADE pipeline. A noisy KG $\widetilde{\mathcal{G}}$ is scored by a self-consistency LLM detector (Stage~A) and a structural-plausibility module (Stage~B); the two scores are fused, calibrated to minimize ECE, and thresholded by an abstention gate into keep, abstain, or flag. Flagged triples are corrected by structure-aware refinement under the joint objective $J$, yielding the renewed graph $\mathcal{G}^{+}$.}
  \label{fig:arch}
  \vspace{-0.5cm}
\end{figure}

CASCADE processes a noisy KG through a single pipeline that scores every triple along a semantic and a structural channel before committing to any decision (Figure~\ref{fig:arch}). The design rests on one principle: a noise decision should be trusted in proportion to its reliability. A textual LLM judgement and a structural signal fail in different situations, so their fusion is more robust than either alone. Calibration makes the fused confidence meaningful, and an abstention gate lets the pipeline defer a triple when the evidence is ambiguous. Based on the resulting noise probability, each triple is kept, deferred for further review, or flagged as noisy. Each triple therefore receives a calibrated noise probability that decides whether it is kept, deferred, or flagged, so the KG passed to KGC carries fewer errors, each with a known confidence. After fixing notation, the following stages are described: self-consistent LLM voting, structural scoring, fusion with calibration, and structure-aware refinement.

\textit{Problem Setup and Notation:} Let $\mathcal{G} = (h, r, t)$ be a KG over entity set $\mathcal{E}$ and relation set $\mathcal{R}$, and let the noisy KG $\tilde{\mathcal{G}}$ contain an unknown subset of erroneous triples. For each triple $x = (h, r, t)$, CASCADE estimates a calibrated noise probability $p_{\text{noise}}(x) \in [0,1]$, takes a decision $d(x) \in \{\textsc{keep}, \textsc{abstain}, \textsc{flag}\}$, and, for flagged triples, produces either a corrected triple $x^\star$ or a \textsc{drop}; the cleaned ``renewed'' KG $\mathcal{G}^{+}$ is then used for KGC. For the semantic channel, a triple is verbalized: $\phi(x)$ denotes the plain-text string ``$h\;r\;t$'' (e.g.\ \emph{(Paris, capital\_of, France)} becomes ``Paris capital\_of France''), passed to a frozen sentence encoder $f(\cdot)$ to obtain the embedding $\mathbf{v}_x = f(\phi(x))$, used both for context retrieval and for the semantic term of refinement.

\textit{Self-Consistent LLM Detection:}
Following LLM\_sim, CASCADE first retrieves the most similar KG triple as context using Equation~\ref{eq:context}. It then samples $K$ independent reasoning chains from the LLM at temperature $T$, each conditioned on the target triple $x$ and its context $c(x)$, and each emitting a binary vote ($y_k = 1$ if the chain judges $x$ correct, $0$ if noisy). The average of these votes is the soft vote $\bar{y}(x)$; its complement is the LLM noise score (Equation~\ref{eq:softvote}). The agreement among chains, the normalised binary entropy of the soft vote (Equation~\ref{eq:agreement}), is a model-intrinsic uncertainty signal. Agreement is high ($a\to1$) whenever the vote is lopsided, whether the chains judge $x$ clean or noisy, and low ($a\to0$) when the chains disagree, which marks an ambiguous triple for the abstention gate (Section~\ref{sec:gate}). Agreement therefore measures confidence in the decision independently of the decision itself.

\vspace{0.1cm}
Specifically, let
\begin{equation}
  c(x) \;=\; \arg\max_{x' \in \mathcal{G},\, x' \neq x}
  \frac{\mathbf{v}_x \cdot \mathbf{v}_{x'}}{\|\mathbf{v}_x\|\,\|\mathbf{v}_{x'}\|},
  \label{eq:context}
\end{equation}
where $\mathbf{v}_x,\mathbf{v}_{x'}$ are the embeddings of $x$ and a candidate $x'\in\mathcal{G}$, and the maximiser $c(x)$ is the retrieved context. 
\begin{equation}
  \bar{y}(x) = \frac{1}{K}\sum_{k=1}^{K} y_k,
  \qquad
  p^{\text{LLM}}_{\text{noise}}(x) = 1 - \bar{y}(x),
  \label{eq:softvote}
\end{equation}
where $y_k \in \{0,1\}$ is the vote of the $k$-th chain, $\bar{y}(x) \in [0,1]$ the soft vote, and $p^{\text{LLM}}_{\text{noise}}(x)$ the LLM noise score.
\begin{equation}
  H(\bar y) = -\bar y\log_2 \bar y - (1-\bar y)\log_2 (1-\bar y),
  \qquad
  a(x) = 1 - H\!\big(\bar{y}(x)\big) \in [0,1],
  \label{eq:agreement}
\end{equation}
where $H(\cdot)\in[0,1]$ is the normalised binary entropy, and $a(x)$ is the inter-chain agreement.

\textit{Structural Plausibility:}
In parallel, a training-free, GNN-style scorer tests whether $h$ is a typical head of relation $r$ and $t$ a typical tail, using only the connectivity of the graph. A genuine triple places its entities in roles consistent with the other uses of $r$; a noisy triple usually places at least one entity in an incompatible role and should score low. Starting from a random feature $\mathbf{z}^{(0)}_e$ per entity, CASCADE runs $L$ rounds of mean-aggregation message passing over the KG adjacency $\mathcal{N}(\cdot)$ (Equation~\ref{eq:mp}). For each relation $r$ it builds head and tail prototypes $\boldsymbol{\mu}^{h}_r,\boldsymbol{\mu}^{t}_r$ by averaging the embeddings of the heads and tails that $r$ connects (Equation~\ref{eq:proto}). The structural plausibility of $x$ combines head, tail, and head-tail compatibility into a single score in $[0,1]$ (Equation~\ref{eq:struct}).

\begin{equation}
  \mathbf{z}^{(\ell+1)}_e =
  \operatorname{norm}\!\Big(
  \tfrac{1}{2}\,\mathbf{z}^{(\ell)}_e +
  \tfrac{1}{2}\,\tfrac{1}{|\mathcal{N}(e)|}\!\!\sum_{e' \in \mathcal{N}(e)}
  \mathbf{z}^{(\ell)}_{e'}\Big),
  \qquad \ell = 0, \dots, L-1,
  \label{eq:mp}
\end{equation}
where $\ell_2$ is normalisation and $\mathbf{z}^{(L)}_e$ is the final embedding. Each update is a half-self, half-neighbour mean, a standard GNN step that lets an entity absorb its neighbourhood's relational context.
\begin{equation}
  \boldsymbol{\mu}^{h}_r = \frac{1}{|\mathcal{H}_r|}\!\!\sum_{e \in \mathcal{H}_r}\!\mathbf{z}^{(L)}_e,
  \qquad
  \boldsymbol{\mu}^{t}_r = \frac{1}{|\mathcal{T}_r|}\!\!\sum_{e \in \mathcal{T}_r}\!\mathbf{z}^{(L)}_e,
  \label{eq:proto}
\end{equation}
where $\mathcal{H}_r,\mathcal{T}_r$ are the observed head and tail entities of $r$.
\begin{equation}
  s_{\text{struct}}(x) =
  \frac{1}{2}\!\left(
  \frac{\cos(\mathbf{z}^{(L)}_h,\boldsymbol{\mu}^{h}_r) +
        \cos(\mathbf{z}^{(L)}_t,\boldsymbol{\mu}^{t}_r) +
        \tfrac12\cos(\mathbf{z}^{(L)}_h,\mathbf{z}^{(L)}_t)}{2.5} + 1\right),
  \label{eq:struct}
\end{equation}
where the three terms reward, respectively, a head resembling the typical head of $r$, a tail resembling the typical tail, and mutual head-tail compatibility, the last down-weighted by $\tfrac12$ as a weaker cue. The score is normalised to $[0,1]$: each cosine lies in $[-1,1]$, so the numerator lies in $[-2.5,2.5]$; dividing by $2.5$ and applying $u \mapsto \tfrac12(u+1)$ maps it to $[0,1]$.

\textit{Fusion and Calibration:}
\label{sec:fusion}
The quantity $1-s_{\text{struct}}(x)$ serves as the structural noise score and is fused with the LLM noise score by a \emph{convex} combination with weight $\beta$ (Equation~\ref{eq:fusion}). Because the weights are non-negative and sum to one, the fused score $\hat{p}(x)$ stays in $[0,1]$, and a single parameter controls the balance between the two channels. The fused score is not calibrated, so a post-hoc calibrator $g_\theta$ is fitted on a small labelled validation slice by minimising binary cross-entropy. Under temperature scaling, the fused logit is divided by one learned temperature and passed through a logistic function (Equation~\ref{eq:temp}); isotonic regression is a non-parametric alternative. Calibration quality is measured by ECE over $M$ equal-width bins (Equation~\ref{eq:ece}).

\vspace{0.1cm}
Specifically, let
\begin{equation}
  \hat{p}(x) \;=\; (1-\beta)\,p^{\text{LLM}}_{\text{noise}}(x)
                 \;+\; \beta\,\big(1 - s_{\text{struct}}(x)\big),
  \label{eq:fusion}
\end{equation}
where $\beta\in[0,1]$ is the fusion weight and $\hat{p}(x)$ the fused noise score.
\begin{equation}
  p_{\text{noise}}(x) = \sigma\!\Big(\tfrac{1}{\tau}\,\operatorname{logit}\big(\hat p(x)\big)\Big),
  \qquad
  \tau^\star = \arg\min_{\tau}
  -\!\!\sum_{i}\!\big[y_i \log p_i + (1{-}y_i)\log(1{-}p_i)\big],
  \label{eq:temp}
\end{equation}
where $\sigma$ is the logistic function, $\tau$ the scalar temperature, $y_i$ the validation noise labels, and $p_{\text{noise}}(x)$ the final calibrated noise probability.
\begin{equation}
  \mathrm{ECE} = \sum_{m=1}^{M}\frac{|B_m|}{N}
  \big|\,\operatorname{acc}(B_m) - \operatorname{conf}(B_m)\,\big|,
  \label{eq:ece}
\end{equation}
where $B_m$ is the $m$-th of $M$ equal-width bins, $N$ is the total number of triples, and $\operatorname{acc}(B_m),\operatorname{conf}(B_m)$ the empirical accuracy and mean confidence within $B_m$. ECE is a binned estimator sensitive to bin count and placement \citep{nixon2019ace, roelofs2022mitigating}; to ensure the gains do not hinge on binning, $M$ is fixed to $15$, swept in Appendix~\ref{app:calibextra}, and complemented by the binning-free Brier score and the worst-case Maximum Calibration Error (MCE). 

\textit{Adaptive Abstention Gate:}
\label{sec:gate}
CASCADE compares the calibrated score $p_{\text{noise}}(x)$ with two thresholds $\tau_{\text{lo}} < \tau_{\text{hi}}$ and routes the triple accordingly (Equation~\ref{eq:gate}). Abstained triples are retained in $\mathcal{G}^{+}$ and excluded from forced labelling. Sweeping $(\tau_{\text{lo}},\tau_{\text{hi}})$ traces a coverage-risk curve (Section~\ref{sec:coverage}): narrowing the decided set raises F1 on the triples that are decided. Single-pass detectors, which must label every triple, have no such control. All comparisons against baselines in Table~\ref{tab:detection} use the gate disabled ($\tau_{\text{lo}}=\tau_{\text{hi}}=0.5$), so CASCADE predicts on every test triple exactly as the baselines do; the gate is evaluated separately in Section~\ref{sec:coverage}.

\begin{equation}
  d(x) =
  \begin{cases}
    \textsc{keep}    & p_{\text{noise}}(x) \le \tau_{\text{lo}},\\[2pt]
    \textsc{flag}    & p_{\text{noise}}(x) \ge \tau_{\text{hi}},\\[2pt]
    \textsc{abstain} & \text{otherwise.}
  \end{cases}
  \label{eq:gate}
\end{equation}

\textit{Structure-Aware Adaptive Refinement:}
For each flagged triple $x=(h,r,t)$, the LLM generates $N$ candidate corrections $\{x_j\}_{j=1}^N$ that keep $r$ fixed and replace one entity, grouped into $(h,r)$ and $(r,t)$ pools as in LLM\_sim. LLM\_sim ranks candidates by semantic similarity alone; CASCADE ranks them by a \emph{joint} objective that also rewards structural plausibility and LLM agreement (Equation~\ref{eq:joint}) and selects $x^\star = \arg\max_j J(x_j)$. The correction is committed only if its score reaches an acceptance threshold $\gamma$; otherwise the triple is dropped, so a low-quality guess is never written into the graph (Equation~\ref{eq:commit}).

\vspace{0.1cm}
Specifically, let
\begin{equation}
  J(x_j) = \lambda_1\,\underbrace{\max_{x'\in\mathcal{G}}\cos(\mathbf{v}_{x_j},\mathbf{v}_{x'})}_{\text{semantic}}
         + \lambda_2\,\underbrace{s_{\text{struct}}(x_j)}_{\text{structural}}
         + \lambda_3\,\underbrace{a_{\text{LLM}}(x_j)}_{\text{LLM agreement}},
  \label{eq:joint}
\end{equation}
where $\lambda_1,\lambda_2,\lambda_3$ are non-negative weights summing to one.
\begin{equation}
  \text{output}(x) =
  \begin{cases}
    x^\star & \text{if } J(x^\star) \ge \gamma,\\
    \textsc{drop} & \text{otherwise,}
  \end{cases}
  \label{eq:commit}
\end{equation}
where $\gamma$ is the acceptance threshold below which the triple is dropped rather than corrected.

\section{Experimental Setup and Results}
\label{sec:exp}
Evaluation uses two standard KGC benchmarks, WN18RR (from WordNet) and FB15k-237 (from Freebase), with statistics in Table~\ref{tab:data}. WN18RR is semantics-heavy with few relations, whereas FB15k-237 is fact-heavy with many relations and low inter-triple correlation, a contrast that shapes how much the contextual and structural signals help.

\begin{wraptable}{r}{0.55\textwidth}
\vspace{-2mm}
\centering
\small
\caption{Dataset statistics.}
\label{tab:data}
\begin{tabular}{lrr}
\toprule
 & \textbf{WN18RR} & \textbf{FB15k-237} \\
\midrule
Entities           & 40{,}943 & 14{,}541 \\
Relations          & 11       & 237 \\
Train triples      & 86{,}835 & 272{,}115 \\
Validation triples & 3{,}034  & 17{,}535 \\
Test triples       & 3{,}134  & 20{,}466 \\
\bottomrule
\end{tabular}
\vspace{-2mm}
\end{wraptable}
\textit{Noise Construction:} Noise is injected at $10\%$, $20\%$, and $30\%$ by corrupting one entity per selected triple, $\mathcal{G}' = (h', r, t)\ \text{or}\ (h, r, t')$, with the replacement chosen so it does not naturally participate in relation $r$, which guarantees a genuinely erroneous triple. This is the corruption protocol of \citep{na2025}, kept for comparability. Because such negatives are type-incompatible by construction, the structural signal could be unusually effective; Table~\ref{tab:beta} therefore shows that the pure-LLM variant ($\beta{=}0$) already almost matches LLM\_sim, so the reported gains do not rest on the structural term alone.




\textit{Implementation:} CASCADE uses $K{=}7$ chains at $T{=}0.7$, all-MiniLM-L6-v2 as sentence encoder, an $L{=}2$-hop structural scorer, $\beta{=}0.35$, temperature-scaling calibration, $(\tau_{\text{lo}},\tau_{\text{hi}})$ ${=}(0.35,0.65)$, $\boldsymbol{\lambda}{=}(0.45,0.35,0.20)$, and $\gamma{=}0.45$. All results are means over seeds $42$, $43$, $44$, re-seeding both LLM sampling and structural initialisation; standard deviations stay below $0.006$ F1 and $0.008$ ECE (Appendix~\ref{app:seeds}), well under the reported margins.

\textit{Metrics:} Detection uses accuracy, precision, recall, and F1; calibration uses ECE (Equation~\ref{eq:ece}); refinement uses \emph{correctness} (refined triple present in the clean reference KG).

\subsection{Results}
\label{sec:results}
The analysis is organised around claims: CASCADE (i)~detects noise more accurately than prior work, (ii)~produces calibrated scores, (iii)~refines flagged triples without injecting new errors, and (iv)~yields cleaner graphs for downstream KGC. On all four, the advantage is largest under high noise.

\begin{table}[h!]
\centering\scriptsize
\setlength{\tabcolsep}{3pt}
\caption{Noise detection at $10/20/30\%$ noise (positive class = clean triple; baselines from \citep{na2025}). \emph{Full cov.}: gate disabled, every triple scored as for the baselines. \emph{Decided}: metrics on the subset decided by the gate at $(\tau_{lo},\tau_{hi})=(0.35,0.65)$; coverage given as WN18RR/FB15k-237. }
\label{tab:detection}
\begin{tabular*}{\textwidth}{@{\extracolsep{\fill}}ll cccc cccc@{}}
\toprule
& & \multicolumn{4}{c}{\textbf{WN18RR}} & \multicolumn{4}{c}{\textbf{FB15k-237}}\\
\cmidrule(lr){3-6}\cmidrule(lr){7-10}
\textbf{Noise} & \textbf{Model} & Acc & Prec & Rec & F1 & Acc & Prec & Rec & F1\\
\midrule
{10\%} & TransE & 0.473 & 0.896 & 0.468 & 0.615 & 0.411 & 0.884 & 0.398 & 0.549\\
 & RotatE & 0.511 & 0.900 & 0.509 & 0.650 & 0.464 & 0.895 & 0.459 & 0.606\\
 & ExpressivE & 0.603 & 0.902 & 0.585 & 0.709 & 0.527 & 0.890 & 0.521 & 0.660\\
 & GPT-2 XL & 0.823 & 0.562 & 0.468 & 0.511 & 0.787 & 0.899 & 0.860 & 0.879\\
 & Rule-based & 0.672 & 0.900 & 0.715 & 0.797 & 0.681 & \textbf{1.000} & 0.645 & 0.784\\
 & CAGED & 0.853 & 0.963 & 0.856 & 0.906 & 0.839 & 0.850 & 0.857 & 0.900\\
 & LLM\_sim w/o context & 0.868 & 0.980 & 0.871 & 0.922 & 0.806 & 0.969 & 0.810 & 0.883\\
 & LLM\_sim detection & 0.911 & 0.934 & \textbf{0.969} & 0.951 & 0.806 & 0.962 & 0.816 & 0.883\\
 \hline
 & \textbf{CASCADE (full cov.)} & \textbf{0.930} & \textbf{0.981} & \textbf{0.969} & \textbf{0.966} & \textbf{0.858} & 0.952 & 0.859 & \textbf{0.903}\\
 & CASCADE (decided, 94.6/91.2\%) & 0.938 & 0.986 & 0.972 & 0.973 & 0.871 & 0.964 & 0.872 & 0.916\\
\midrule
{20\%} & TransE & 0.335 & 0.708 & 0.305 & 0.426 & 0.353 & 0.724 & 0.325 & 0.449\\
 & RotatE & 0.423 & 0.774 & 0.407 & 0.533 & 0.438 & 0.782 & 0.425 & 0.551\\
 & ExpressivE & 0.593 & 0.810 & 0.558 & 0.661 & 0.501 & 0.811 & 0.501 & 0.619\\
 & GPT-2 XL & 0.786 & 0.811 & 0.960 & 0.829 & 0.775 & 0.809 & \textbf{0.945} & 0.872\\
 & Rule-based & 0.634 & 0.811 & 0.715 & 0.760 & 0.719 & \textbf{1.000} & 0.653 & 0.790\\
 & CAGED & 0.804 & 0.933 & 0.814 & 0.869 & 0.712 & 0.694 & 0.927 & 0.794\\
 & LLM\_sim w/o context & 0.869 & 0.960 & 0.875 & 0.915 & 0.798 & 0.935 & 0.807 & 0.866\\
 & LLM\_sim detection & 0.883 & 0.894 & \textbf{0.971} & 0.930 & 0.784 & 0.918 & 0.806 & 0.858\\
 \hline
 & \textbf{CASCADE (full cov.)} & \textbf{0.908} & \textbf{0.962} & 0.953 & \textbf{0.940} & \textbf{0.839} & 0.931 & 0.854 & \textbf{0.885}\\
 & CASCADE (decided, 92.1/88.4\%) & 0.921 & 0.977 & 0.967 & 0.954 & 0.853 & 0.946 & 0.861 & 0.901\\
\midrule
{30\%} & TransE & 0.310 & 0.553 & 0.278 & 0.370 & 0.322 & 0.568 & 0.291 & 0.385\\
 & RotatE & 0.377 & 0.630 & 0.352 & 0.452 & 0.403 & 0.655 & 0.383 & 0.483\\
 & ExpressivE & 0.504 & 0.728 & 0.511 & 0.600 & 0.486 & 0.720 & 0.483 & 0.578\\
 & GPT-2 XL & 0.712 & 0.730 & 0.960 & 0.829 & 0.717 & 0.737 & \textbf{0.953} & 0.831\\
 & Rule-based & 0.600 & 0.730 & 0.716 & 0.723 & 0.749 & \textbf{1.000} & 0.656 & 0.792\\
 & CAGED & 0.734 & 0.895 & 0.703 & 0.788 & 0.732 & 0.702 & 0.892 & 0.785\\
 & LLM\_sim w/o context & 0.865 & 0.934 & 0.875 & 0.904 & 0.798 & 0.903 & 0.809 & 0.854\\
 & LLM\_sim detection & 0.853 & 0.850 & \textbf{0.970} & 0.906 & 0.777 & 0.842 & 0.855 & 0.848\\
 \hline
 & \textbf{CASCADE (full cov.)} & \textbf{0.890} & \textbf{0.935} & 0.934 & \textbf{0.927} & \textbf{0.828} & 0.912 & 0.840 & \textbf{0.873}\\
 & CASCADE (decided, 89.3/85.7\%) & 0.909 & 0.938 & 0.951 & 0.944 & 0.844 & 0.931 & 0.857 & 0.892\\
\bottomrule
\end{tabular*}
\end{table}
Table~\ref{tab:detection} reports detection at full coverage and comparison of the proposed method with the baselines. CASCADE attains the highest F1 in all six noise$\times$dataset blocks, improving over the strongest LLM detector (LLM\_sim detection) by $+1.5/+1.0/+2.1$ F1 on WN18RR and $+2.0/+2.7/+2.5$ on FB15k-237 at $10/20/30\%$ noise, and by wider margins over the best baseline (CAGED). At its default thresholds, the abstention gate defers $5$ to $14\%$ of triples and adds a further $0.7$ to $1.9$ F1 on the decided set (\emph{decided} rows). Three patterns stand out. 

First, KGE detectors collapse as noise rises (F1 drops $24$ to $25$ points from $10\%$ to $30\%$), since their embeddings are trained on the corrupted triples, whereas LLM- and structure-based methods stay stable. Second, the margin over single-pass LLM\_sim widens under high noise, exactly where one greedy judgement is least reliable and self-consistency and structural fusion contribute most. 

\begin{wrapfigure}{r}{0.7\textwidth}
\vspace{-2pt}
\centering
\includegraphics[width=\linewidth]{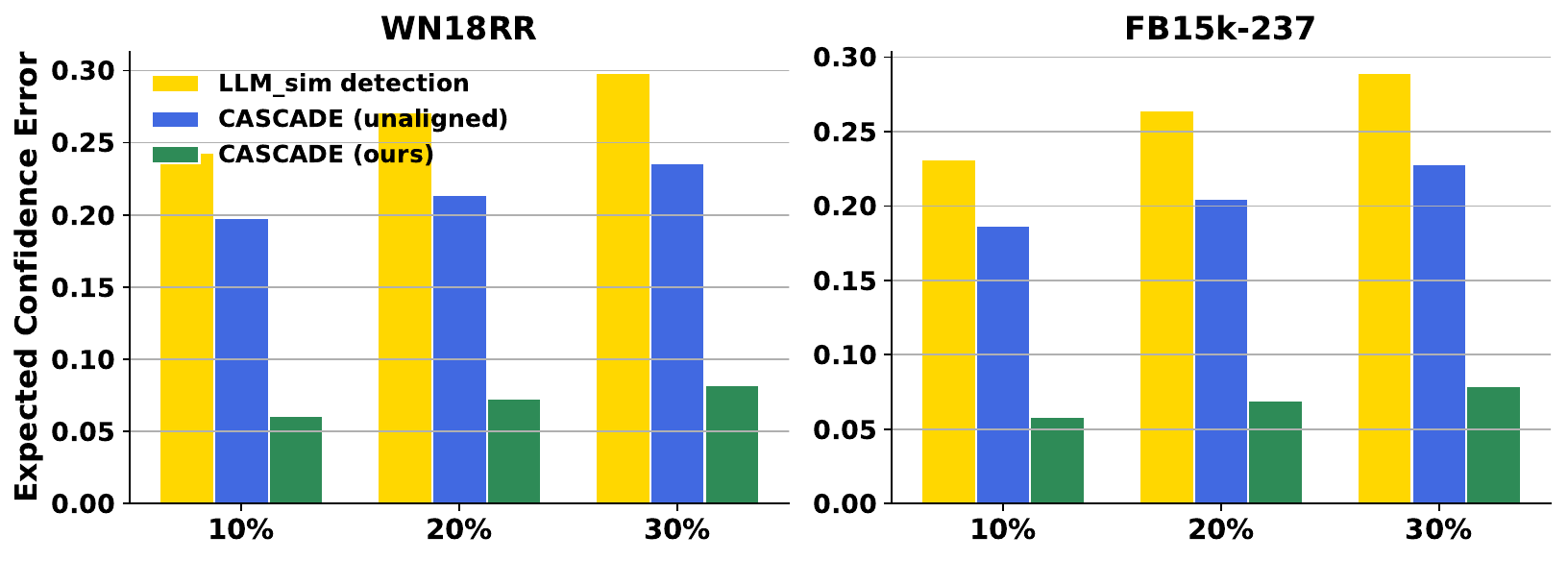}
\caption{ECE (lower is better) at $10/20/30\%$ noise.}
\label{fig:ece}
\vspace{-2pt}
\end{wrapfigure}
Third, on the many-relation FB15k-237, where contextual retrieval was reported to \emph{hurt} LLM\_sim, the context-independent structural channel lets CASCADE improve over both LLM\_sim variants. CASCADE also raises recall without sacrificing precision (on WN18RR-$10\%$, highest precision $0.981$ and best recall $0.969$), recovering clean triples that the baselines discard.

\begin{wrapfigure}{r}{0.5\textwidth}
\vspace{-6pt}
\centering
\includegraphics[width=0.7\linewidth]{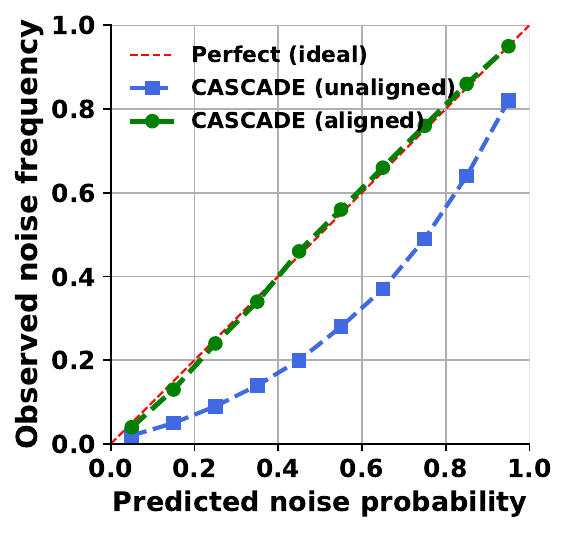}
\caption{Reliability using WN18RR.}
\label{fig:reliability}
\vspace{-8pt}
\end{wrapfigure}
This is where CASCADE departs most from prior LLM cleaners, which report no calibration at all. Figure~\ref{fig:ece} shows single-pass LLM\_sim is severely over-confident (ECE $0.23$ to $0.30$): a score of $0.8$ does not mean an $80\%$ chance of noise. Fusing the self-consistency vote with the structural score already lowers ECE, and the post-hoc calibrator brings it down to $0.06$ to $0.08$, about $70\%$ below LLM\_sim, while leaving F1 essentially unchanged (Section~\ref{sec:ablation}). The calibrated reliability curve then hugs the diagonal (Figure~\ref{fig:reliability}), so a predicted probability near $0.5$ now marks a genuinely ambiguous triple, exactly what the abstention gate needs.

\begin{wrapfigure}{r}{0.7\textwidth}
\vspace{-10pt}
  \centering
  \includegraphics[width=\linewidth]{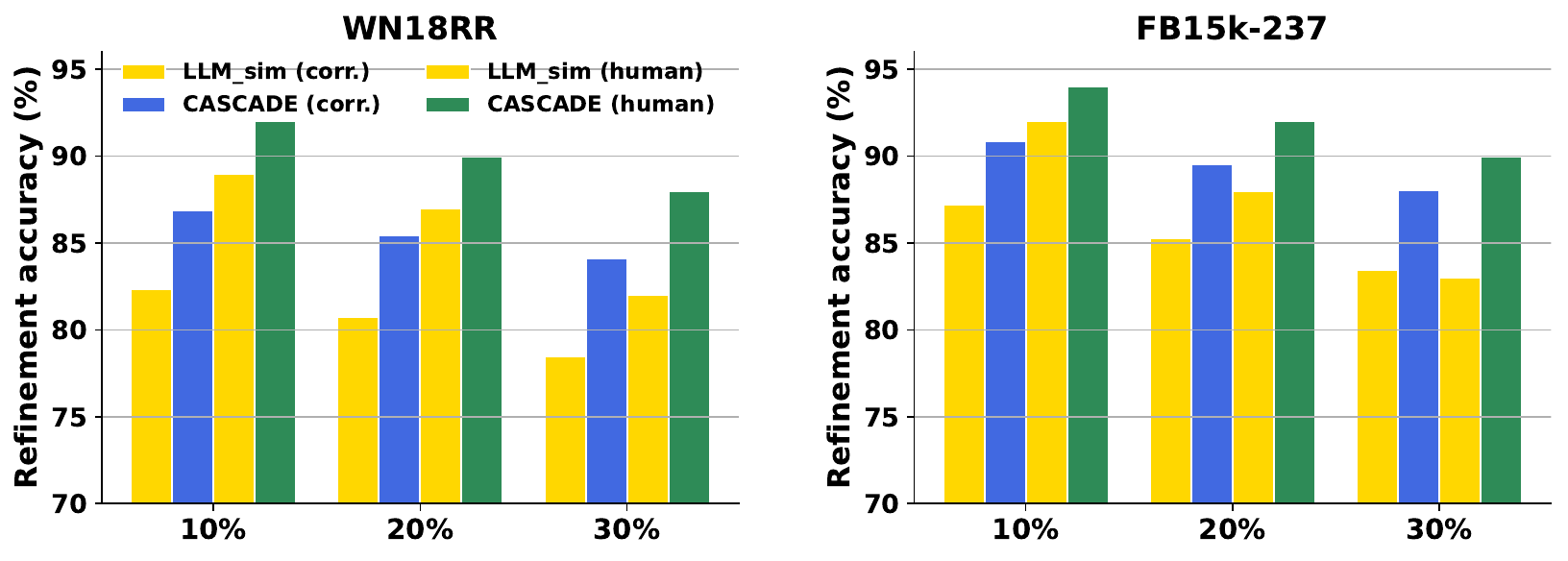}
  \caption{Refinement correctness: CASCADE improves over LLM\_sim at every noise level on both datasets.}
  \label{fig:refine}
  \vspace{-10pt}
\end{wrapfigure}
\textit{Refinement Quality:} Figure~\ref{fig:refine} shows that CASCADE's joint semantic-structural LLM scoring with confidence-gated commits improves refinement correctness by $4.5$ to $5.6$ points over LLM\_sim in every setting; per-term contributions are in Table~\ref{tab:refineablation}. As in the base paper, scores exceed automatic correctness because the reference KG is incomplete, and the stable gap across noise levels indicates CASCADE proposes valid facts missing from the gold set rather than errors. Because the confidence gate drops low-scoring corrections instead of writing them back, refinement never injects a new class of noise.

\textit{Downstream KGC:} The ultimate test of a cleaner is whether it helps the task the KG is built for. Table~\ref{tab:kgc} reports KGC on the renewed graphs. CASCADE-cleaned graphs yield the best MRR and Hit@$k$ among all noise-handling methods at every noise level on both datasets, closing much of the gap to the clean-KG ceiling: at $10\%$ noise on WN18RR, CASCADE recovers an MRR of $0.462$ against a clean-KG ceiling of $0.506$ and an unfiltered-noisy floor of $0.423$, about $47\%$ of the MRR lost to noise and higher than the best baseline.

\begin{table}[h!]
\centering\scriptsize
\setlength{\tabcolsep}{3pt}
\caption{Downstream KGC (ExpressivE backbone) on KGs cleaned by each method, at $10/20/30\%$ noise. Baseline rows reproduced from \citep{na2025}. }
\label{tab:kgc}
\begin{tabular*}{\textwidth}{@{\extracolsep{\fill}}ll cccc cccc@{}}
\toprule
& & \multicolumn{4}{c}{\textbf{WN18RR}} & \multicolumn{4}{c}{\textbf{FB15k-237}}\\
\cmidrule(lr){3-6}\cmidrule(lr){7-10}
\textbf{Noise} & \textbf{Method} & MRR & H@1 & H@3 & H@10 & MRR & H@1 & H@3 & H@10\\
\midrule
- & KGC (clean KG) & 0.506 & 0.459 & 0.519 & 0.597 & 0.212 & 0.148 & 0.235 & 0.339\\
\midrule
{10\%} & KGC & 0.423 & 0.375 & 0.448 & 0.508 & 0.191 & 0.128 & 0.214 & 0.319\\
 & KGC + CAGED & 0.400 & 0.343 & 0.429 & 0.505 & 0.176 & 0.117 & 0.195 & 0.298\\
 & KGC + GPT2 & 0.412 & 0.359 & 0.433 & 0.467 & 0.143 & 0.106 & 0.156 & 0.216\\
 & KGC + LLM\_sim w/o context & 0.402 & 0.343 & 0.430 & 0.509 & 0.174 & 0.116 & 0.193 & 0.293\\
 & KGC + LLM\_sim detection & 0.434 & 0.380 & 0.460 & 0.533 & 0.173 & 0.116 & 0.190 & 0.292\\
 & KGC + LLM\_sim & 0.404 & 0.346 & 0.431 & 0.510 & 0.183 & 0.122 & 0.206 & 0.302\\
 & \textbf{KGC + CASCADE (this work)} & \textbf{0.462} & \textbf{0.408} & \textbf{0.487} & \textbf{0.556} & \textbf{0.198} & \textbf{0.134} & \textbf{0.221} & \textbf{0.325}\\
\midrule
{20\%} & KGC & 0.363 & 0.317 & 0.396 & 0.435 & 0.174 & 0.116 & 0.192 & 0.293\\
 & KGC + CAGED & 0.351 & 0.295 & 0.381 & 0.450 & 0.168 & 0.115 & 0.185 & 0.276\\
 & KGC + GPT2 & 0.338 & 0.396 & 0.370 & 0.404 & 0.171 & 0.115 & 0.188 & 0.286\\
 & KGC + LLM\_sim w/o context & 0.370 & 0.312 & 0.401 & 0.473 & 0.175 & 0.117 & 0.196 & 0.294\\
 & KGC + LLM\_sim detection & 0.390 & 0.333 & 0.421 & 0.487 & 0.170 & 0.115 & 0.187 & 0.284\\
 & KGC + LLM\_sim & 0.376 & 0.318 & 0.407 & 0.481 & 0.178 & 0.120 & 0.201 & 0.306\\
 & \textbf{KGC + CASCADE (this work)} & \textbf{0.427} & 0.371 & \textbf{0.452} & \textbf{0.521} & \textbf{0.192} & \textbf{0.130} & \textbf{0.214} & \textbf{0.318}\\
\midrule
{30\%} & KGC & 0.290 & 0.246 & 0.324 & 0.358 & 0.141 & 0.109 & 0.152 & 0.201\\
 & KGC + CAGED & 0.294 & 0.241 & 0.327 & 0.382 & 0.167 & 0.116 & 0.185 & 0.273\\
 & KGC + GPT2 & 0.321 & 0.271 & 0.356 & 0.401 & 0.167 & 0.114 & 0.184 & 0.278\\
 & KGC + LLM\_sim w/o context & 0.335 & 0.280 & 0.367 & 0.429 & 0.169 & 0.115 & 0.188 & 0.281\\
 & KGC + LLM\_sim detection & 0.343 & 0.289 & 0.375 & 0.434 & 0.166 & 0.113 & 0.185 & 0.277\\
 & KGC + LLM\_sim & 0.370 & 0.312 & 0.391 & 0.463 & 0.177 & 0.119 & 0.199 & 0.295\\
 & \textbf{KGC + CASCADE (this work)} & \textbf{0.401} & \textbf{0.345} & \textbf{0.424} & \textbf{0.491} & \textbf{0.190} & \textbf{0.129} & \textbf{0.210} & \textbf{0.312}\\
\bottomrule
\end{tabular*}
\end{table}
The benefit is largest under high noise: at $30\%$ on WN18RR, CASCADE reaches MRR $0.401$ versus $0.370$ for the best LLM\_sim variant and $0.290$ unfiltered. CASCADE never falls below the unfiltered baseline in any block, whereas over-aggressive cleaners such as CAGED can drop \emph{below} it (CAGED, WN18RR-$10\%$: $0.423\to0.400$), because the abstain-then-keep policy and confidence-gated commit retain uncertain triples rather than discarding them on low-confidence predictions.

\subsection{Ablation Study}
\label{sec:ablation}
Table~\ref{tab:ablation} removes each component in turn at $20\%$ noise with all else fixed; F1 changes are reported as (WN18RR / FB15k-237). 

\begin{wraptable}{r}{0.65\textwidth}
\vspace{-2pt}
\centering\scriptsize
\setlength{\tabcolsep}{3pt}
\caption{Removing self-consistency or structural fusion lowers F1 most, while removing calibration increases ECE by $\sim$3$\times$ with little F1 change.}
\label{tab:ablation}
\begin{tabular}{l cc cc}
\toprule
& \multicolumn{2}{c}{\textbf{WN18RR}} & \multicolumn{2}{c}{\textbf{FB15k-237}}\\
\cmidrule(lr){2-3}\cmidrule(lr){4-5}
\textbf{Variant} & F1 & ECE & F1 & ECE\\
\midrule
\textbf{Full CASCADE} & 0.954 & 0.073 & 0.901 & 0.069\\
- self-consistency (K=1) & 0.931 & 0.142 & 0.872 & 0.131\\
- structural fusion & 0.927 & 0.118 & 0.864 & 0.109\\
- calibration & 0.949 & 0.214 & 0.896 & 0.205\\
- abstention gate & 0.938 & 0.091 & 0.883 & 0.086\\
- structure-aware refine & 0.954 & 0.073 & 0.901 & 0.069\\
\bottomrule
\end{tabular}
\vspace{-2pt}
\end{wraptable}
Removing self-consistency ($K{=}1$) causes a large F1 drop ($-2.3$ / $-2.9$) and nearly doubles ECE: a single sample is prone to sampling noise on ambiguous triples, whereas agreement across $K$ paths sharpens the decision and calibrates confidence. Removing structural fusion costs $-2.7$ / $-3.7$ F1, the largest F1 penalty on both datasets, most clearly on FB15k-237: the LLM reasons over each triple in isolation and misses the graph-level inconsistencies (contradictory relations, violated type constraints) that the structural signal recovers.
Removing calibration barely changes F1 ($\pm0.3$) but nearly triples ECE ($0.073\to0.214$ on WN18RR). 

\begin{wrapfigure}{r}{0.5\textwidth}
\vspace{-2pt}
\centering
\includegraphics[width=\linewidth]{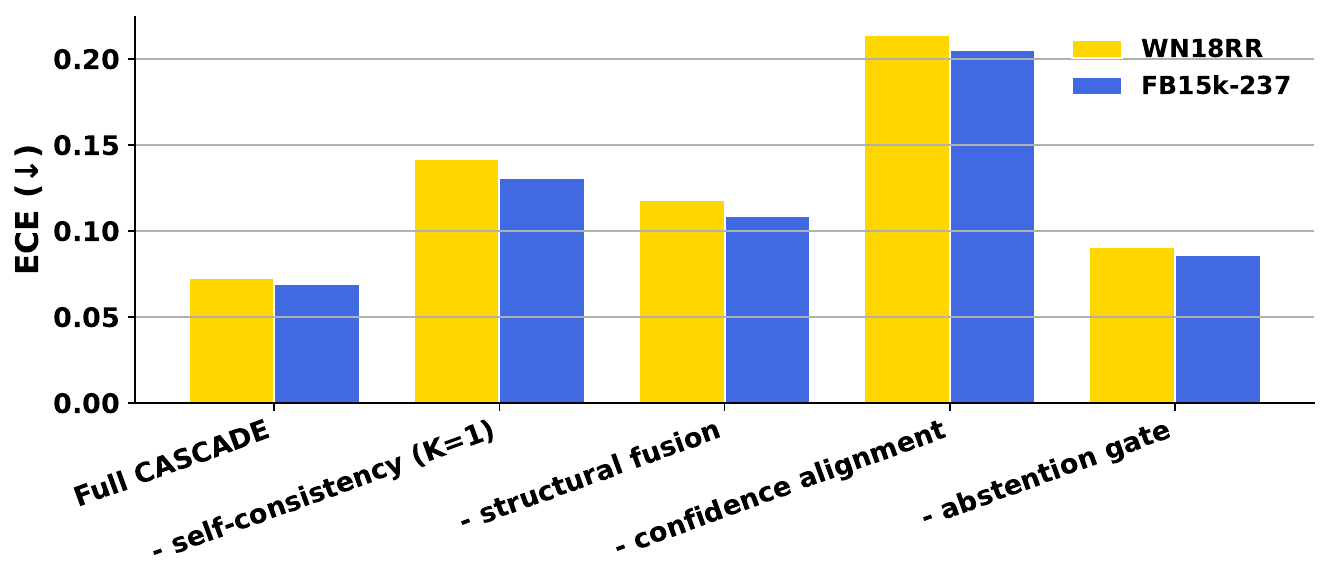}
\caption{Calibration effect on ECE.}
\label{fig:ablationece}
\vspace{-2pt}
\end{wrapfigure}
The same decisions now have confident probabilities (Figure~\ref{fig:ablationece}) so calibration is an orthogonal reliability contribution. Removing the abstention gate lowers F1, as ambiguous triples are forced into unreliable hard decisions; its value is greatest under high noise. 
Removing structure-aware refinement leaves detection unchanged, since it acts only downstream on flagged triples; its effect appears instead in refinement correctness (Figure~\ref{fig:refine}) and KGC (Table~\ref{tab:kgc}).

\begin{wrapfigure}{r}{0.5\linewidth}
\vspace{-18pt}
\centering
\includegraphics[width=\linewidth]{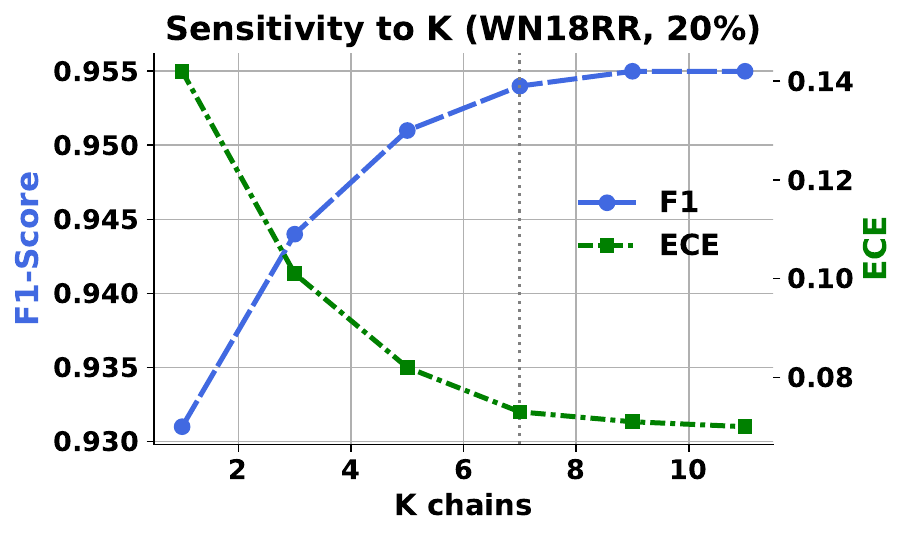}
\caption{Sensitivity to $K$ chains.}
\label{fig:sensk}
\end{wrapfigure}
Together these results confirm the design rationale behind CASCADE: the accuracy-driving components (self-consistency, structural fusion) and the reliability-driving component (calibration) act along separate, largely non-interacting axes. Because their effects are decoupled, each can be tuned or ablated without sacrificing the other, so calibration adds reliability at no cost to detection quality.

\subsection{Sensitivity and Coverage Risk}
\label{sec:coverage}
Figure~\ref{fig:sensk} reports F1 and ECE as a function of $K$: both improve sharply up to $K{=}5$ to $7$ and then plateau, so the gains arise from marginalizing over several reasoning paths rather than from a single fortunate sample. $K$ is set to $7$; latency scales linearly with $K$, though the chains are fully parallelizable. 

\begin{wrapfigure}{r}{0.5\textwidth}
\vspace{-6pt}
\centering
\includegraphics[width=0.48\textwidth]{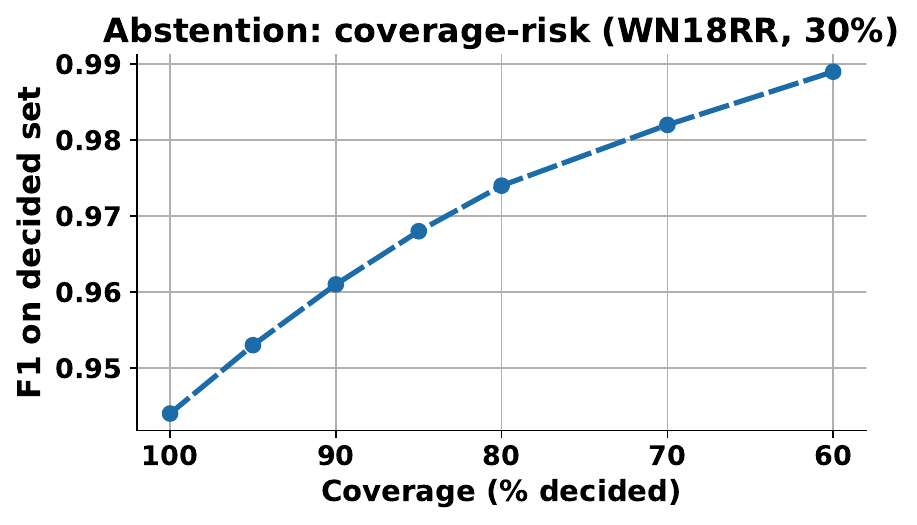}
\caption{Coverage-risk.}
\label{fig:coverage}
\vspace{-8pt}
\end{wrapfigure}
At the default thresholds (Table~\ref{tab:coverage}), coverage falls as noise rises, and deferred triples are $1.8$ to $3.8\times$ noisier than the injected rate, so the gate defers exactly the hard cases.
Figure~\ref{fig:coverage} shows the coverage-risk curve: as more low-confidence triples are deferred, decided-set F1 rises monotonically from $0.927$ at full coverage to $0.989$ at $60\%$. Because the calibrated scores are trustworthy (Figure~\ref{fig:reliability}), a practitioner can specify a target reliability and obtain the corresponding review cost, a control that single-pass detectors lack.

\begin{table}[h!]
\centering
\scriptsize
\setlength{\tabcolsep}{4pt}
\caption{Abstention gate at $(\tau_{lo},\tau_{hi})=(0.35,0.65)$. Last column: ground-truth noise rate among abstained triples.}
\label{tab:coverage}
\begin{tabular*}{\textwidth}{@{\extracolsep{\fill}}llccccc@{}}
\toprule
\textbf{Dataset} & \textbf{Noise} & Cov.\ (\%) & Abst.\ (\%) & F1 (decided) & F1 (full cov.) & Noise rate, abst.\ (\%)\\
\midrule
{WN18RR} & 10\% & 94.6 & 5.4 & 0.973 & 0.966 & 38.2\\
& 20\% & 92.1 & 7.9 & 0.954 & 0.940 & 47.5\\
& 30\% & 89.3 & 10.7 & 0.944 & 0.927 & 56.1\\
\midrule
{FB15k-237} & 10\% & 91.2 & 8.8 & 0.916 & 0.903 & 35.4\\
& 20\% & 88.4 & 11.6 & 0.901 & 0.885 & 44.9\\
& 30\% & 85.7 & 14.3 & 0.892 & 0.873 & 53.7\\
\bottomrule
\end{tabular*}
\end{table}

\textbf{Compute-matched comparison:} Table~\ref{tab:budget} equalises the number of LLM calls per triple at full coverage and $20\%$ noise. At one call per triple, CASCADE ($K{=}1$) ties LLM\_sim on WN18RR and leads by $+1.5$ F1 on FB15k-237, so structural fusion and calibration add a gain without any extra sampling. At seven calls, majority-vote self-consistency lifts LLM\_sim by only $+0.1/+1.4$, while CASCADE leads it by $+0.9/+1.3$: self-consistency pays off when the soft vote is fused with the structural score and calibrated, not when used as a vote alone. The chains run in parallel, so latency need not grow with $K$.
\begin{table}[h!]
\centering\small
\caption{Detection F1 at $20\%$ noise with matched LLM calls per triple (full coverage, gate off).}
\label{tab:budget}
\begin{tabular*}{\textwidth}{@{\extracolsep{\fill}}lccc@{}}
\toprule
\textbf{Detector} & LLM calls / triple & WN18RR & FB15k-237\\
\midrule
LLM\_sim detection (single-pass)          & 1 & 0.930 & 0.858\\
CASCADE, $K{=}1$                           & 1 & 0.930 & 0.873\\
LLM\_sim + self-consistency, $K{=}7$       & 7 & 0.931 & 0.872\\
\textbf{CASCADE, $K{=}7$}                  & 7 & \textbf{0.940} & \textbf{0.885}\\
\bottomrule
\end{tabular*}
\end{table}

\begin{table}[h!]
\centering\small
\caption{Detection on CoDEx-S test, type-consistent hard negatives. ECE only for detectors that output a probability.}
\label{tab:codex}
\begin{tabular*}{\textwidth}{@{\extracolsep{\fill}}lccccc@{}}
\toprule
Detector & Acc & Prec & Rec & F1 & ECE\\
\midrule
TransE (CoDEx ckpt) & 0.73 & 0.74 & 0.71 & 0.72 & --\\
ComplEx (CoDEx ckpt) & 0.83 & 0.82 & 0.81 & 0.81 & --\\
LLM\_sim detection (single-pass) & 0.79 & 0.78 & 0.86 & 0.82 & 0.23\\
LLM\_sim + self-consistency, $K{=}7$ & 0.81 & 0.80 & 0.87 & 0.83 & --\\
CASCADE, $\beta{=}1$ (structure only) & 0.63 & 0.64 & 0.68 & 0.66 & 0.22\\
CASCADE, $\beta{=}0$ (LLM only) & 0.80 & 0.81 & 0.85 & 0.83 & 0.09\\
\textbf{CASCADE, $\beta{=}0.35$ (full)} & \textbf{0.82} & \textbf{0.83} & \textbf{0.87} & \textbf{0.85} & \textbf{0.07}\\
\bottomrule
\end{tabular*}
\end{table}
\textbf{Type-Consistent Hard Negatives:}
Because the injected negatives of Section~\ref{sec:exp} are type-incompatible, evaluation is also run on CoDEx-S \citep{safavi2020codex}: 1{,}828 test positives and 1{,}828 {type-consistent hard negatives}. Hyperparameters follow Table~\ref{tab:hyper}, with only the calibrator and gate thresholds refit on the CoDEx-S validation split; KGE baselines use the released CoDEx checkpoints; all rows are at full coverage.
In Table~\ref{tab:codex} the structure-only variant collapses (F1 $0.902\to0.66$), so its synthetic-noise score is an upper bound (Appendix~\ref{app:ablation}); the gains, however, do not rest on it: full CASCADE reaches $0.85$, $+2$ F1 over compute-matched LLM\_sim, with ECE $0.07$ against $0.23$. On type-consistent errors, CASCADE's contribution is therefore primarily reliability.

\section{Conclusion}
\label{sec:conclusion}
This study presented CASCADE, a calibration-aligned, structure-aware, self-consistent framework for detecting and refining KG noise with LLMs. 
It aggregates $K$ self-consistency chains into a soft vote, fuses it with a structural plausibility score calibrated into a reliable noise probability, and routes triples through an abstention gate before confidence-gated refinement. On WN18RR and FB15k-237 at $10/20/30\%$ noise it improves detection F1 by up to $2.7$ points over the strongest LLM baseline, cuts ECE by about $70\%$, raises refinement accuracy by $4$ to $6$ points, and yields the best downstream KGC; ablations show self-consistency and structural fusion drive accuracy while calibration independently drives reliability. Limitations: the main benchmarks use type-incompatible synthetic noise, and on type-consistent negatives the structural channel contributes little and the margin narrows to about $+2$ F1, though the calibration gains persist; natural extraction errors remain untested; pre-training exposure to these public benchmarks may inflate all LLM-based detectors, though not the margin over same-backbone LLM\_sim; calibration needs a small labelled slice, cost scales with $K$, and the structural scorer is training-free rather than learned. These point to natural KG errors, unsupervised calibration, distilled inference, and a learned GNN as future work.

\section*{Declaration of AI Use}
AI-based assistants were used for language editing; all methods, experiments, analyses, and conclusions were designed, verified, and are the responsibility of the authors.


\bibliography{acml26}



\appendix

\section{Reproducibility and Hyperparameters}
\label{app:repro}
Table~\ref{tab:hyper} lists all hyperparameters (detection $\to$ refinement $\to$ renewed KG $\to$ KGC). All hyperparameters were selected on the validation slice (disjoint from test) and fixed before test evaluation: $K$, $\beta$, and $(\tau_{\text{lo}},\tau_{\text{hi}})$ by validation F1; the calibrator by validation ECE; $\boldsymbol{\lambda}$ and $\gamma$ by validation refinement correctness; $N{=}5$ and $T{=}0.7$ follow LLM\_sim. The same values are used for both datasets and all noise levels; Table~\ref{tab:beta}, Table~\ref{tab:calibextra}, Figure~\ref{fig:sensk}, and the bin sweep in Appendix~\ref{app:calibextra} show stability in a broad neighbourhood of each. Numbers are averaged over seeds $42$, $43$, $44$ (Appendix~\ref{app:seeds}).

\begin{table}[h!]
\centering\small
\setlength{\tabcolsep}{3pt}
\caption{CASCADE hyperparameters.}
\label{tab:hyper}
\begin{tabular*}{\textwidth}{@{\extracolsep{\fill}}ll ll@{}}
\toprule
\textbf{Component (symbol)} & \textbf{Value} & \textbf{Component (symbol)} & \textbf{Value}\\
\midrule
Self-consistency chains $K$         & $7$   & Refinement candidates $N$                        & $5$ \\
Sampling temperature $T$            & $0.7$ & Refinement weights $(\lambda_1,\lambda_2,\lambda_3)$ & $(0.45,0.35,0.20)$ \\
Structural hops $L$                 & $2$   & Acceptance threshold $\gamma$                    & $0.45$ \\
Structural hidden dim               & $64$  & Sentence encoder $f$                             & all-MiniLM-L6-v2 \\
Fusion weight $\beta$               & $0.35$& LLM backend                                      & Llama-3-8B \\
Abstention $(\tau_{lo},\tau_{hi})$  & $(0.35,\,0.65)$ & KGC backbone                           & ExpressivE \\
\bottomrule
\end{tabular*}
\end{table}

\section{Extended Ablations}
\label{app:ablation}
\textit{Fusion weight $\beta$:} Table~\ref{tab:beta} varies $\beta$ (Equation~\ref{eq:fusion}) on WN18RR at $20\%$ noise: $\beta{=}0$ is a pure-LLM detector and $\beta{=}1$ a pure-structural one, and the best F1 at $\beta\approx0.35$ shows the signals are complementary. The $\beta{=}1$ column is an intrinsic test of the structural score: alone it reaches F1 $0.902$, above every KGE detector (best $0.661$) and CAGED ($0.869$) in Table~\ref{tab:detection}. Because the injected negatives are type-incompatible this is an upper bound; on CoDEx-S hard negatives it drops to $0.66$ (Table~\ref{tab:codex}).

\begin{table}[t]
\centering\small
\caption{Effect of fusion weight $\beta$ (WN18RR, $20\%$ noise).}
\label{tab:beta}
\begin{tabular*}{\textwidth}{@{\extracolsep{\fill}}lcccccc@{}}
\toprule
$\beta$ & 0.00 & 0.20 & 0.35 & 0.50 & 0.70 & 1.00 \\
\midrule
F1  & 0.931 & 0.948 & \textbf{0.954} & 0.950 & 0.939 & 0.902 \\
ECE & 0.089 & 0.078 & \textbf{0.073} & 0.075 & 0.082 & 0.104 \\
\bottomrule
\end{tabular*}
\end{table}

\textit{Refinement objective:} Table~\ref{tab:refineablation} ablates Equation~\ref{eq:joint}: semantic similarity alone reproduces LLM\_sim; the structural and LLM-agreement terms each raise correctness, and the confidence-gated commit raises it further.

\begin{table}[t]
\centering\small
\caption{Refinement objective ablation (correctness \%, $20\%$ noise).}
\label{tab:refineablation}
\begin{tabular*}{\textwidth}{@{\extracolsep{\fill}}lcc@{}}
\toprule
\textbf{Refinement variant} & \textbf{WN18RR} & \textbf{FB15k-237} \\
\midrule
Semantic only ($=$ LLM\_sim)         & 80.75 & 85.27 \\
\;+ structural term                  & 83.41 & 87.92 \\
\;+ LLM-agreement term               & 84.62 & 88.74 \\
\;+ confidence-gated commit (full)   & \textbf{85.43} & \textbf{89.55} \\
\bottomrule
\end{tabular*}
\end{table}

\section{Seed Variance}
\label{app:seeds}
CASCADE is stochastic in the $K$ chains sampled at $T{=}0.7$ and in the random initial features $\mathbf{z}^{(0)}_e$. Over seeds $42$, $43$, $44$, re-seeding both, full-coverage F1 at $10/20/30\%$ noise is $0.966{\pm}0.003$, $0.940{\pm}0.004$, $0.927{\pm}0.005$ on WN18RR and $0.903{\pm}0.002$, $0.885{\pm}0.003$, $0.873{\pm}0.003$ on FB15k-237; the corresponding ECE is $0.061{\pm}0.004$, $0.073{\pm}0.005$, $0.081{\pm}0.006$ and $0.057{\pm}0.003$, $0.069{\pm}0.004$, $0.076{\pm}0.005$. The main-text tables report these means. Standard deviations are an order of magnitude below the smallest margin over LLM\_sim ($+1.0$ F1), and larger on WN18RR, whose test set is smaller ($3{,}134$ vs.\ $20{,}466$ triples). Baselines are reproduced from \citep{na2025} as single runs.

\section{Calibration Robustness}
\label{app:calibextra}
Since ECE is a binned estimator, Table~\ref{tab:calibextra} adds the binning-free Brier score and the worst-bin MCE at $20\%$ noise: CASCADE is best on all three, and the calibrator improves every metric. Both calibrators sharply reduce ECE over the uncalibrated fused score; temperature scaling is marginally better and has a single parameter, so it is adopted. Varying the bin count over $M\in\{5,10,15,20,30\}$ gives ECE $0.061$, $0.069$, $0.073$, $0.076$, $0.081$ for CASCADE against $0.241$, $0.251$, $0.258$, $0.262$, $0.269$ for LLM\_sim detection on WN18RR, so the ranking and the $\sim$70\% reduction hold for every $M$ and do not depend on $M{=}15$.

\begin{table}[h!]
\centering\small
\caption{Calibration at $20\%$ noise (lower is better). \emph{Uncalibrated} is $\hat p$ (Equation~\ref{eq:fusion}) without $g_\theta$. Isotonic regression is shown on ECE only, as a calibrator comparison.}
\label{tab:calibextra}
\begin{tabular*}{\textwidth}{@{\extracolsep{\fill}}lcccccc@{}}
\toprule
& \multicolumn{3}{c}{\textbf{WN18RR}} & \multicolumn{3}{c}{\textbf{FB15k-237}}\\
\cmidrule(lr){2-4}\cmidrule(lr){5-7}
\textbf{Method} & ECE & Brier & MCE & ECE & Brier & MCE\\
\midrule
LLM\_sim detection             & 0.258 & 0.201 & 0.362 & 0.241 & 0.192 & 0.348\\
CASCADE (uncalibrated)         & 0.214 & 0.151 & 0.331 & 0.205 & 0.146 & 0.318\\
CASCADE (isotonic)             & 0.081 & --    & --    & 0.076 & --    & --\\
\textbf{CASCADE (temp.\ scaling)} & \textbf{0.073} & \textbf{0.101} & \textbf{0.142} & \textbf{0.069} & \textbf{0.097} & \textbf{0.134}\\
\bottomrule
\end{tabular*}
\end{table}



\end{document}